\documentclass[10pt, logo, copyright]{nvidiatechreport}

\usepackage{nicefrac}       

\usepackage[numbers]{natbib}
\usepackage{tabto}
\usepackage{xspace}
\usepackage{adjustbox}
\usepackage{wrapfig}
\usepackage{dblfloatfix}
\usepackage{footmisc}
\usepackage{float}
\usepackage{capt-of}
\usepackage{graphicx}
\usepackage{subcaption}
\graphicspath{{assets/}}
\usepackage{makecell}
\usepackage{multirow}
\usepackage{array}

\usepackage{booktabs}
\usepackage{tabularx}
\usepackage{listings}
\usepackage{authblk}

\usepackage{amsmath,amsfonts,bm}

\def\eqref#1{equation~\ref{#1}}

\def\1{\bm{1}}

\DeclareMathAlphabet{\mathsfit}{\encodingdefault}{\sfdefault}{m}{sl}
\SetMathAlphabet{\mathsfit}{bold}{\encodingdefault}{\sfdefault}{bx}{n}

\newcommand{\toolPenalty}{\ensuremath{\alpha}}
\newcommand{\toolBonus}{\ensuremath{\beta}}

\newcommand{\psolve}{\ensuremath{p_{\mathrm{solve}}}}
\newcommand{\toolRate}{\ensuremath{p}}
\newcommand{\accRand}{\ensuremath{\mathrm{acc}_{\mathrm{random}}}}
\newcommand{\accOracle}{\ensuremath{\mathrm{acc}_{\mathrm{oracle}}}}

\newcommand{\BOE}{\ensuremath{\mathrm{BOE}}}

\newcommand{\claimnum}[2]{#2}

\usepackage[capitalize,noabbrev]{cleveref}

\crefname{appendix}{Appendix}{Appendices}
\Crefname{appendix}{Appendix}{Appendices}

\title{Delegate Only the Hard Ones: Difficulty-Aware RL for Efficient Hybrid Intelligence}
\author[1]{Hanning Zhang}
\author[2]{Huizi Mao}
\author[2]{Shizhe Diao}
\author[2]{Jindong Jiang}
\author[2]{Hao Zhang}
\author[1,2]{Zhen Dong}
\author[2]{Song Han}
\author[2]{Pavlo Molchanov}
\affil[1]{University of California, Santa Barbara}
\affil[2]{NVIDIA}

\begin{abstract}

Recent advances in local computing hardware and small language models (SLMs) are making it increasingly practical to run capable language agents directly on personal devices. As these local models become strong enough to solve an increasing fraction of complex tasks, an appealing paradigm is to handle most computation locally while selectively delegating only the most difficult cases to a more capable cloud model. However, realizing this paradigm requires the local model to recognize its own capability boundary: it must determine when it can solve a task itself and when external assistance is necessary. Existing methods that train such behavior treat every expert call as a cost, which can only lower the reward, even on problems the local model cannot solve alone. We argue that help is not always a cost. In this work, we train a self-orchestrating local model using reinforcement learning alone. The orchestrator can invoke a cloud expert as a tool at any point during its reasoning, incorporate the expert's response, and continue to produce the final answer. We extend GRPO with difficulty-aware reward shaping, which penalizes expert calls on problems the orchestrator can already solve and rewards them on problems it can not, with difficulty estimated online from its own no-expert solve rate. We further introduce Random and Oracle bounds to characterize expected accuracy as a function of delegation rate. Compared with heuristic rewards and prior delegation methods, our orchestrator achieves the best balance between accuracy and expert usage, and its expert calls follow problem difficulty closely. Despite being trained only on single-turn reasoning tasks, the learned delegation behavior transfers to the multi-turn personal-assistant benchmark Claw-Eval, where the orchestrator exceeds the Oracle bound while using only a small part of the expert's tokens. 
Our code is available at \url{https://github.com/hanningzhang/reasoning_delegation}.

\end{abstract}

\begin{document}
\maketitle

\section{Introduction}
\label{section:introduction}

Production coding and computer-use agents such as Claude Code~\citep{anthropic_claude_code_overview}, Codex~\citep{openai_codex_web}, and Cursor~\citep{cursor_cli} typically keep their reasoning loop in the cloud. Meanwhile, increasingly capable small language models and more powerful personal computing hardware are making it practical to run capable agents directly on local devices. This creates an appealing local-first alternative: let a small on-device model handle most of the work and consult a stronger cloud model only when necessary, reducing cloud cost and latency while keeping more user data local~\citep{zhou2019edge,wang2025empowering,qu2025mobile,li2025collaborativeinferencelearningedge}. 
A central problem in this setting is selective delegation: the local model must recognize the boundary of its own capabilities and decide when to solve a problem itself and when to ask for help.
Most earlier small--large model systems make this decision externally through routers or cascades~\citep{chen2023frugalgpt,ong2024routellm,ding2024hybridllmcostefficientqualityaware}, and recent work has begun to train the small model itself to selectively request assistance~\citep{fang2026bridgingondevicecloudllms,zeng2026learningseekhelpdynamic,kon2026sweprotegelearningselectivelycollaborate,chen2026jointcontinuallearninglocal}.
These methods limit expert use with rules that are fixed or set before training: a reward gap between solving alone and solving with help, a bound on the fraction of problems that may call the expert, or difficulty labels computed from the base model.
However, they always treat consulting the expert as a cost, which can only lower the reward of a correct answer during reinforcement learning.
We instead argue that help is not always a cost: calling the expert can also be further rewarded, not only penalized.
On problems the local model rarely solves alone, a correct answer that uses the expert should receive a high reward.
How to design RL rewards that give such fine-grained, difficulty-aware feedback on each expert call and adapt online to the model's own evolving ability remains largely unexplored.

In this work, we train a Qwen3-4B-Instruct orchestrator~\citep{qwen3report} to learn selective delegation using reinforcement learning alone. The orchestrator can call a stronger cloud expert as a tool at any point in its reasoning, incorporate the response, and write the final answer itself. We train it with GRPO~\citep{shao2024deepseekmath} and introduce difficulty-aware reward shaping: expert calls receive less reward on problems the orchestrator can usually solve alone and more reward on problems it rarely solves, where difficulty is estimated online from the no-expert solve rate within each rollout group. This avoids delegation budgets, difficulty labels, prompt filtering, and supervised warm-up. We also argue that accuracy alone is insufficient for evaluating delegation, since higher accuracy can be obtained simply by calling the expert more often. 
We therefore introduce Random and Oracle bounds that compare policies at the same delegation rate, together with a Budget-Oracle Efficiency metric; details are given in \Cref{section:bounds}.

\begin{figure}[t]
  \centering
  \includegraphics[width=0.98\textwidth]{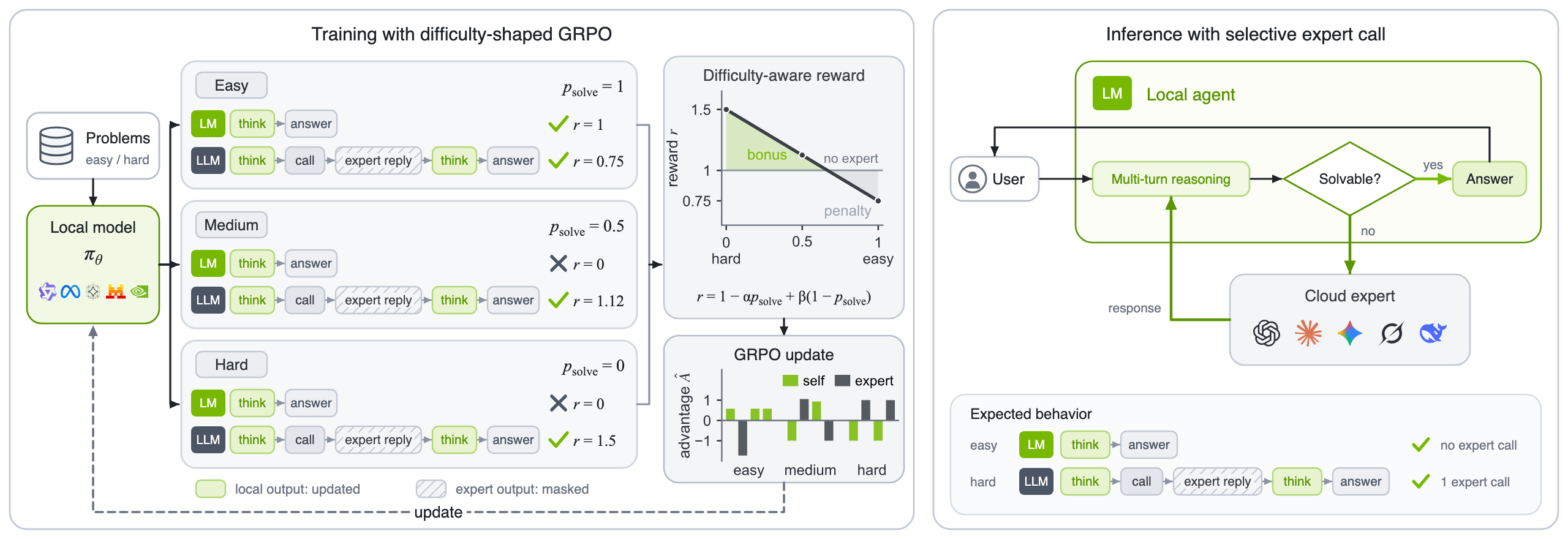}
  \caption{Overview of our method. During training, a correct expert call earns less reward on easy problems and more on hard ones, where difficulty is the no-expert solve rate $\psolve$ within each group. At inference, the local agent answers easy queries itself and calls the cloud expert only for hard ones.}
  \label{fig:overview}
\end{figure}


Our experiments show that the learned orchestrator delegates selectively rather than simply relying on the expert. Compared with heuristic reward designs and prior delegation methods, it achieves the best balance between accuracy and expert usage on AIME-2025~\citep{aime25} and GPQA~\citep{rein2024gpqa}, and its expert calls follow problem difficulty most closely. On AIME-2025, it delegates fewer than half of the problems, almost approaches the expert's accuracy, and goes furthest beyond the Oracle bound while using less than half of the expert's output tokens. Although trained only on reasoning tasks, it transfers to the multi-turn personal-assistant benchmark Claw-Eval~\citep{ye2026clawevaltrustworthyevaluationautonomous}, where it again exceeds the Oracle bound and uses only a small part of the expert's tokens. For easier benchmarks MATH-500~\citep{hendrycks2021math} and AMC23~\citep{amc23}, it remains almost entirely local.
Additionally, replacing the expert with a stronger model improves accuracy without retraining the orchestrator, which shows that the learned delegation behavior works with different experts.


Our contributions are:
\begin{itemize}
  \item \textbf{Difficulty-aware selective delegation.} We introduce a simple GRPO reward-shaping method that teaches a local model when to seek expert assistance using its online no-expert solve rate, without delegation budgets, difficulty labels, prompt filtering, or warm-ups. Unlike prior methods, it rewards expert calls on hard problems instead of only penalizing them.
  \item \textbf{Delegation-aware evaluation.} We introduce Random and Oracle bounds and Budget-Oracle Efficiency to evaluate how effectively expert calls are allocated at a given delegation rate.
  \item \textbf{Empirical analysis of learned delegation.} On AIME-2025 and GPQA, our method delegates more selectively than heuristic rewards and previous delegation methods. The learned behavior transfers to the multi-turn Claw-Eval benchmark, and the orchestrator stays almost fully local on easier benchmarks.
\end{itemize}

\section{Related Work}
\label{section:related_work}

\paragraph{Routing, collaboration, and learned tool use.}
There have been diverse studies on coordinating multiple models to improve the overall performance.
Routers pick a model for each query from the prompt~\citep{ong2024routellm,ding2024hybridllmcostefficientqualityaware}, and cascades pass a query to a larger model when the small model's answer seems unreliable~\citep{chen2023frugalgpt,aggarwal2025automixautomaticallymixinglanguage,dekoninck2025cascade}.
Other methods let the two models share one response, for example by deciding which model generates each token or reasoning step~\citep{leviathan2023speculative,zheng2025citercollaborativeinferenceefficient,akhauri2025splitreasonlearningoffloadreasoning}.
In most of these methods, the small model is not trained to decide when to ask for help.
RL has also taught models when to call tools such as search engines~\citep{feng2025retool,jin2025searchr1trainingllmsreason}, including other models under cost-aware rewards~\citep{su2025toolorchestra,zhang2025routerr1teachingllmsmultiround}, while learning to defer~\citep{mozannar2020defer,geifman2017selective} learns when a fixed predictor should hand an input to an expert.

\paragraph{Learning when to ask for help.}
\label{sec:related-work}
There has also been work on teaching small language models to actively seek help.
\citet{fang2026bridgingondevicecloudllms} propose GAPG, which trains an on-device model with RL to request cloud help, using a fixed reward per outcome, a budget on the help-request rate, and prompt filtering by whether any on-device sample is correct; the cloud answer then replaces the local one.
\citet{zeng2026learningseekhelpdynamic} introduces Dynamic Collaboration which penalizes requests using easy/hard labels assigned before training. We refer it to DynaCollab in the paper.
And \citet{chen2026jointcontinuallearninglocal} proposes DA-GRPO, a constraint RL which subtracts a call cost from each sample's reward with a weight determined by whether the help-request rate exceeds a preset budget. 
However, all of the existing methods view seeking help as a cost, and penalize such behaviour compared to local model solving the problem itself.
We instead claim that only calling experts on easy problems require penalty, and calling experts on the most difficult problems is encouraged.
As a result, \textbf{we provide a simple, fine-grained reward shaping for learning when to delegate}.
We add one term to the GRPO reward, based on how often the current policy solves a problem without the expert within its group of rollouts.
This solve rate is continuous and is updated as the policy learns.
The term penalizes expert calls on problems the orchestrator already solves and rewards them on problems it cannot.
Our method is also more efficient as it does not need delegation budget, pre-assigned difficulty labels, supervised warm-up, or judge models.
\Cref{app:related} provides a more detailed discussion of related work.

\section{Method}
\label{section:method}

\Cref{section:method:shaping} describes the training objective for the on-device orchestrator, and we introduce the evaluation strategies of the delegation in \Cref{section:bounds}.

\subsection{Difficulty-Aware Reward Shaping}
\label{section:method:shaping}

We train a small local agent to selectively delegate to a larger expert with Group Relative Policy Optimization (GRPO) \citep{shao2024deepseekmath}.
The local agent is presented with a problem and may either answer directly or delegate to a cloud expert whose response is then added into the on-device orchestrator's reasoning chain.
The objective is selectivity: delegations should concentrate on the problems the orchestrator can not solve itself, while easy problems should be answered without consulting the expert.
We achieve this with a minimal, principled perturbation of GRPO, a \emph{difficulty-aware reward shaping} that reads the within-group success rate of \emph{no-tool} rollouts and uses it as a per-problem difficulty proxy.
For each rollout~$i$ that is correct \emph{and} used the tool, the reward is augmented by
\begin{equation}
  \text{shaping}_i \;=\; -\,\toolPenalty \cdot \psolve \;+\; \toolBonus \cdot (1 - \psolve),
  \label{eq:shaping}
\end{equation}
where $\psolve$ is the within-group fraction of \textbf{no-tool rollouts} on the same problem that produced a correct answer, $\toolPenalty$ penalizes tool use on problems the model can already solve, and $\toolBonus$ rewards tool use on problems the model cannot.
We place a mask of zero on the expert's tokens to prevent the local agent from learning to imitate the expert; only the local agent's own decision tokens enter the GRPO update.
In summary, the reward of rollout~$i$ takes one of three values:
\begin{equation}
  r_i \;=\;
  \begin{cases}
    0, & \text{if the answer is incorrect}, \\
    1, & \text{if the answer is correct without delegation}, \\
    1 + \text{shaping}_i, & \text{if the answer is correct with delegation}.
  \end{cases}
  \label{eq:reward}
\end{equation}
Incorrect rollouts receive no shaping, so the shaping term only changes how correct rollouts are ranked against each other.
A correct delegated rollout scores above a correct direct answer only when $\psolve < \toolBonus / (\toolPenalty + \toolBonus)$, which means the problem is hard for the local agent. We leave the introduction of GRPO in Section~\ref{app:grpo}.

\subsection{Evaluating Delegation: Random and Oracle Bounds}
\label{section:bounds}

Accuracy alone does not show whether an orchestrator delegates well, because \textbf{accuracy also rises when it simply delegates more}, resulting in higher costs.
We therefore compare each policy with \textbf{two reference bounds} at the same delegation rate: one delegates problems at random, and the other delegates only the problems the untrained orchestrator can not solve.
The bounds do not depend on how the orchestrator is trained.

\paragraph{Setting and notation.}
For an orchestrator policy $\pi$, we write $\mathrm{Acc}(\pi)$ for its accuracy and $\toolRate(\pi)$ for its delegation rate, the fraction of problems on which it consults the expert at least once.
For a fixed orchestrator we define two anchor quantities: the \emph{no-expert accuracy} $a_0$, measured with expert access disabled on every instance for the base model, and the \emph{always-expert accuracy} $a_1$, measured with the expert consulted on every instance. In practice, we measure $a_1$ by letting the expert answer every problem directly.
We assume that the expert also solves every problem that the orchestrator solves on its own.
The gap between $a_1$ and $a_0$ then comes only from problems the orchestrator gets wrong, and the expert solves these problems with probability
\begin{equation}
  q_e \;=\; \frac{a_1 - a_0}{1 - a_0}.
  \label{eq:expert_success}
\end{equation}

\paragraph{Random allocation lower bound.}
Suppose a policy picks the problems to delegate at random, sending each one to the expert with probability $\toolRate$.
It gets accuracy $a_1$ on the delegated problems and $a_0$ on the rest, so its expected accuracy is
\begin{equation}
  \accRand(\toolRate) \;=\; (1-\toolRate)\,a_0 \;+\; \toolRate\,a_1 \;=\; a_0 + (a_1 - a_0)\,\toolRate.
  \label{eq:random_bound}
\end{equation}
Plotted against $\toolRate$, this is a straight line from $a_0$ to $a_1$ with slope $a_1 - a_0$.
A policy that lies above this line delegates better than at random, which means it can tell which problems are hard for it.

\paragraph{Oracle allocation upper bound.}
Consider an oracle that knows in advance which instances the orchestrator would fail unaided and spends its delegation budget on those instances first.
As long as $\toolRate \le 1 - a_0$, the oracle only sends problems that the orchestrator would get wrong, and the expert solves each of them with probability $q_e$, its success rate on these hard problems.
Once $\toolRate$ passes $1 - a_0$, all such problems have already been sent, so delegating more does not help.
The resulting accuracy is
\begin{equation}
  \accOracle(\toolRate) \;=\;
  \begin{cases}
    a_0 + q_e\,\toolRate, & \toolRate \le 1-a_0, \\[2pt]
    a_0 + q_e\,(1-a_0) \;=\; a_1, & \toolRate \ge 1-a_0.
  \end{cases}
  \label{eq:oracle_bound}
\end{equation}
The Oracle bound therefore rises until $\toolRate^{\star} = 1 - a_0$, the fraction of problems the orchestrator gets wrong on its own, and stays at $a_1$ after that.
Delegating more than this fraction of problems cannot improve accuracy any further.

\paragraph{Exceeding the Oracle bound and BOE.}
The Oracle bound assumes that the orchestrator's own ability stays at its untrained level, so only its choice of problems can improve.
A trained policy can still go above this bound, because training can also make the orchestrator better at solving problems on its own.
To show where a policy stands relative to the bound, we report its Budget-Oracle Efficiency (BOE), the ratio of its accuracy to the Oracle bound at its own delegation rate:
\begin{equation}
  \BOE(\pi) \;=\; \frac{\mathrm{Acc}(\pi)}{\accOracle\big(\toolRate(\pi)\big)}.
  \label{eq:boe}
\end{equation}
\textbf{Larger BOE implies better efficiency.} A BOE of near 1 means the policy matches the oracle, and a BOE above 1 means it goes beyond it.

\section{Experimental Setup}
\label{section:setup}

\paragraph{Models and training.}

The on-device orchestrator is Qwen3-4B-Instruct-2507~\citep{qwen3report}, and the remote expert is GPT-OSS-20B~\citep{openai2025gptoss120bgptoss20bmodel}, using its default medium reasoning effort with no explicit output-token limit.
When consulted, the expert receives only the original problem, together with a fixed instruction to solve it step by step and provide a boxed answer; its response is appended to the orchestrator's context and masked from the policy update.
The training set contains near 180K problems sampled from DAPO-Math-17k~\citep{yu2025dapoopensourcellmreinforcement}, SCP-116K~\citep{lu2025scp116khighqualityproblemsolutiondataset}, Reasoning Gym~\citep{stojanovski2025reasoninggymreasoningenvironments}, DeepScaleR-Preview~\citep{deepscaler2025}, and the math subset of Nemotron-RL-Super~\citep{nvidia2026nemotron3superopen}.
We combine these sources so that the data covers a broad range of domains and difficulty levels.
We apply GRPO with the difficulty-aware shaping of \Cref{section:method:shaping} directly, without supervised fine-tuning, using $\toolPenalty = 0.25$, $\toolBonus = 0.50$, 8 rollouts per problem, and at most 4 turns per rollout.
We train the models with a learning rate of $1\times10^{-6}$, a global batch size of 512 trajectories, and a maximum configured response length of 12,288 tokens.
Training uses the SLIME framework~\citep{slime_github}, extended to expose the expert as a tool, on 16 NVIDIA H100 GPUs in total: eight for policy training and rollout and eight for expert serving.

\paragraph{Baseline Settings.} We compare our method with both heuristic reward designs and a few popular delegation strategies. 
Specifically, for heuristic reward designs, we implement an \textbf{outcome-only} reward that is decided only by the correctness of the final answer, and a \textbf{tool-penalty} reward where we add a fixed discount on correct answers using the expert.
For delegation strategies, we compare with \textbf{GAPG} \citep{fang2026bridgingondevicecloudllms}, \textbf{DynaCollab} \citep{zeng2026learningseekhelpdynamic}, and \textbf{DA-GRPO} \citep{chen2026jointcontinuallearninglocal}, which we all discuss in Related Work in Section~\ref{sec:related-work}.
All the baseline methods use the same dataset and SLIME framework for RL experiments.
We pick the hyperparameters from the original papers and GitHub repos to ensure the best performance we can achieve.
We train each method 3 times and use the average as the results to reduce randomness.

\paragraph{Evaluation.}
We evaluate our model and the baselines on the mathematical reasoning benchmark AIME-2025~\citep{aime25} considering its difficulty, as well as out-of-domain benchmarks GPQA \citep{rein2024gpqa} and Claw-Eval \citep{ye2026clawevaltrustworthyevaluationautonomous}. 
We also evaluate the models on easy benchmarks AMC23~\citep{amc23} and MATH-500~\citep{hendrycks2021math} for cross-dataset generalization.
For AIME-2025 and GPQA, we sample 16 responses per problem at temperature 0.6 and report the average performance.
The other benchmarks give more stable results, so we sample 3 responses per problem.
Expert-token cost counts the expert's output tokens and excludes on-device computation given their large cost difference.
We evaluate the models by their accuracy, the BOE relative to the Oracle bound, the expert-call rate, the expert-difficulty correlation, and the token efficiency.
We measure the difficulty of each problem by the no-expert solve rate of the base model.
A problem is easy if this solve rate is at least 0.7 and hard if it is below 0.3.
The expert-difficulty correlation is the Pearson correlation across problems between difficulty (1 - \psolve) and the expert-call rate.
Considering the relatively poor performance, we instead use GPT-OSS-120B as the expert for GPQA and Claw-Eval.

\begin{figure}[t]
  \centering
  \begin{subfigure}[t]{0.49\textwidth}
    \centering
    \includegraphics[width=\linewidth]{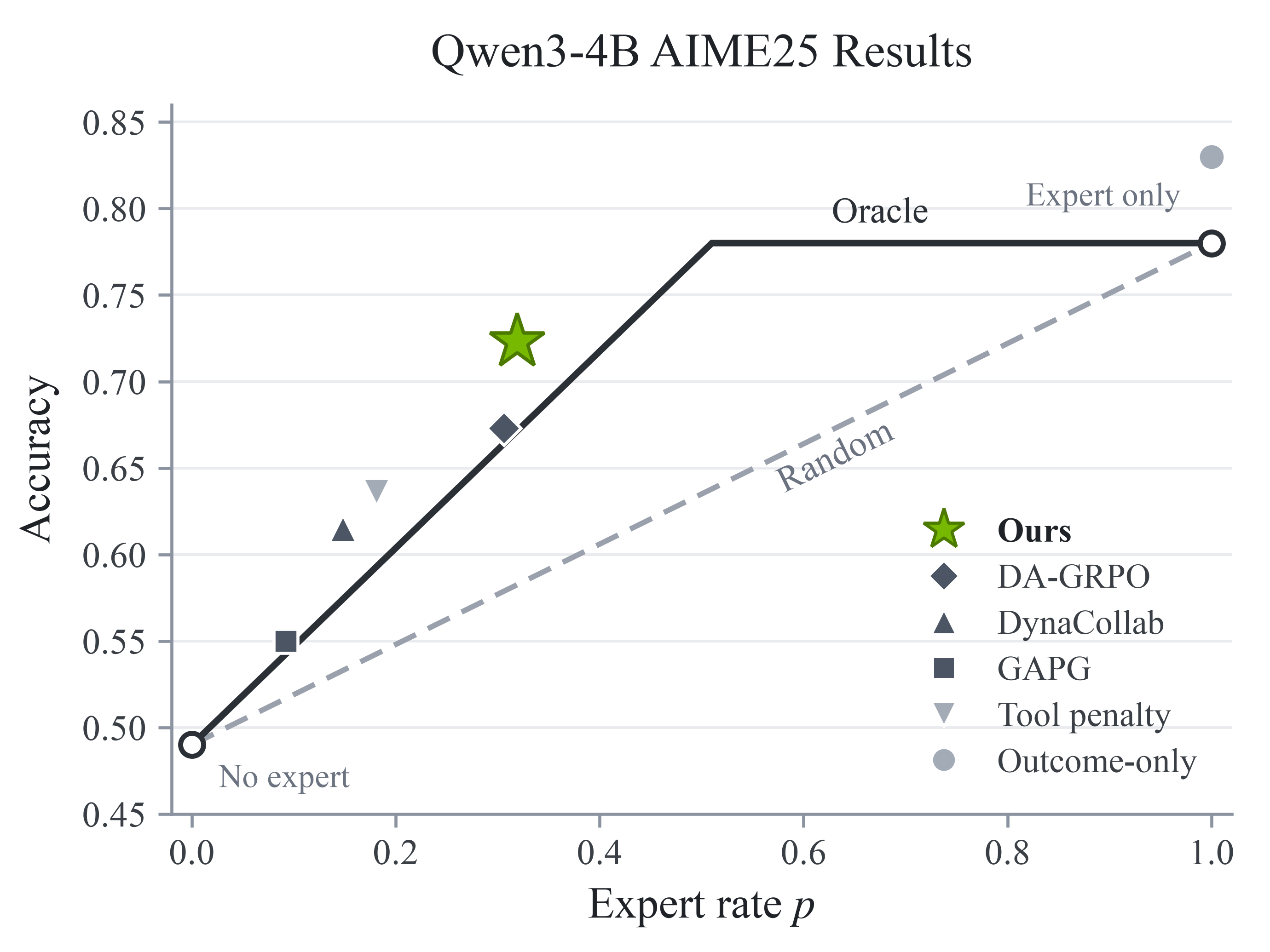}
    \caption{Qwen3-4B evaluation results on AIME25.}
    \label{fig:frontier}
  \end{subfigure}\hfill
  \begin{subfigure}[t]{0.49\textwidth}
    \centering
    \includegraphics[width=\linewidth]{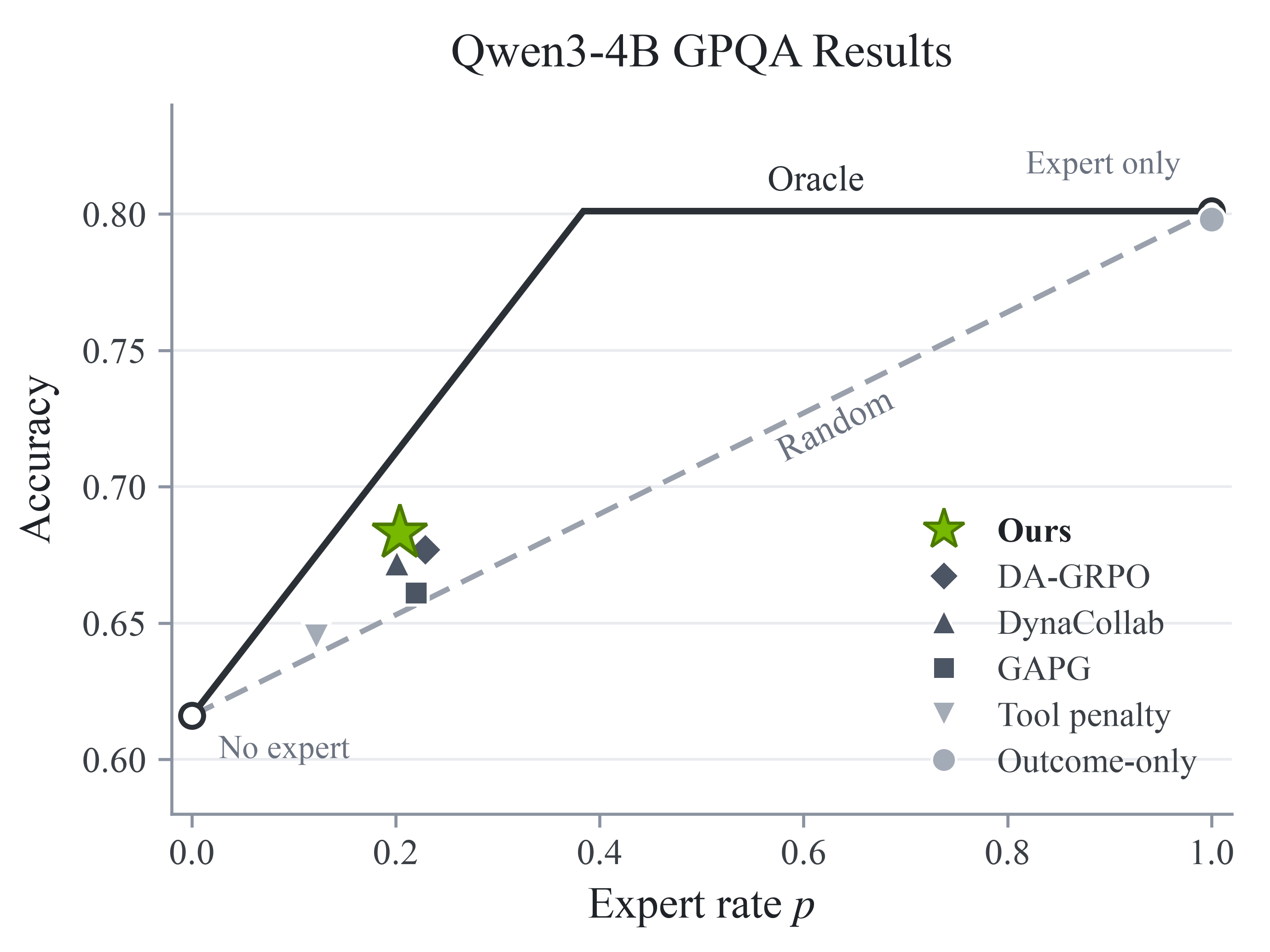}
    \caption{Qwen3-4B evaluation results on GPQA.}
    \label{fig:frontier_gpqa}
  \end{subfigure}
  \caption{Accuracy versus delegation rate of all methods.
    The dashed and solid lines are the Random and Oracle bounds of \Cref{section:bounds}, computed from the orchestrator before training.}
  \label{fig:frontier_and_climb}
\end{figure}

\section{Main Results}
\label{section:results}

\definecolor{oursrow}{RGB}{228,241,204}
\definecolor{priorrow}{RGB}{238,238,238}

\begin{table}[t]
\centering
\caption{Results on AIME25 and GPQA. \textbf{Bold} and \underline{underlined} denote the best and second-best results, excluding Outcome-only, which calls the expert on every problem. The accuracies (\%) of the base and expert models are given next to each benchmark name.}
\label{tab:main_results}
\resizebox{\columnwidth}{!}{%
\begin{tabular}{l cccccc}
\toprule
\multirow{2}{*}{\textbf{Method}} & \multirow{2}{*}{Accuracy (\%)} & \multirow{2}{*}{Tool rate} & \multirow{2}{*}{BOE} & Easy & Hard & Expert-difficulty \\
 & & & & tool rate & tool rate & correlation ($r$) \\
\midrule
\multicolumn{7}{c}{\large\textbf{AIME25}\normalsize\quad(Base: 49.0, Expert: 78.0)} \\
\addlinespace[2pt]
Outcome-only & 83.0 & 1.000 & 1.064 & 1.000 & 1.000 & -- \\
Tool penalty & 63.6 & 0.181 & \underline{1.072} & 0.031 & 0.346 & 0.626 \\
\rowcolor{priorrow}
GAPG~\citep{fang2026bridgingondevicecloudllms} & 55.0 & 0.092 & 1.015 & 0.006 & 0.174 & 0.440 \\
\rowcolor{priorrow}
DynaCollab~\citep{zeng2026learningseekhelpdynamic} & 61.5 & 0.148 & 1.070 & 0.025 & 0.286 & 0.570 \\
\rowcolor{priorrow}
DA-GRPO~\citep{chen2026jointcontinuallearninglocal} & \underline{67.3} & 0.306 & 1.013 & 0.031 & 0.585 & \underline{0.719} \\
\rowcolor{oursrow}
Ours & \textbf{72.3} & 0.319 & \textbf{1.077} & 0.013 & 0.594 & \textbf{0.758} \\
\midrule
\multicolumn{7}{c}{\large\textbf{GPQA}\normalsize\quad(Base: 61.6, Expert: 80.1)} \\
\addlinespace[2pt]
Outcome-only & 79.8 & 1.000 & 0.996 & 1.000 & 1.000 & -- \\
Tool penalty & 64.5 & 0.122 & \underline{0.956} & 0.046 & 0.227 & 0.416 \\
\rowcolor{priorrow}
GAPG~\citep{fang2026bridgingondevicecloudllms} & 66.1 & 0.220 & 0.916 & 0.112 & 0.362 & \underline{0.489} \\
\rowcolor{priorrow}
DynaCollab~\citep{zeng2026learningseekhelpdynamic} & 67.2 & 0.201 & 0.945 & 0.096 & 0.317 & 0.448 \\
\rowcolor{priorrow}
DA-GRPO~\citep{chen2026jointcontinuallearninglocal} & \underline{67.7} & 0.229 & 0.934 & 0.109 & 0.363 & 0.457 \\
\rowcolor{oursrow}
Ours & \textbf{68.3} & 0.204 & \textbf{0.957} & 0.069 & 0.357 & \textbf{0.493} \\
\bottomrule
\end{tabular}%
}
\end{table}

\subsection{Accuracy and Delegation Efficiency}
\label{section:results:headline}

\paragraph{Experimental Results}

We first compute the bounds of \Cref{section:bounds} from the orchestrator before training.
On AIME-2025, the orchestrator scores $a_0 = \claimnum{anchor.no_tool_baseline}{0.49}$ without the expert, and the expert alone scores $a_1 = \claimnum{anchor.always_tool_ceiling}{0.78}$.
By \Cref{eq:expert_success}, the expert solves the problems that the orchestrator gets wrong with probability $q_e \approx \claimnum{anchor.expert_success_on_wrong}{0.569}$.
The Random bound is then $\accRand(\toolRate) = 0.49 + 0.29\,\toolRate$, and the Oracle bound is $\accOracle(\toolRate) = 0.49 + 0.569 \cdot \min(\toolRate, \claimnum{bound.saturation_knee}{0.51})$.
On GPQA, where GPT-OSS-120B is the expert, the bounds are computed in the same way from $a_0 = 0.616$ and $a_1 = 0.801$.
\Cref{tab:main_results} and \Cref{fig:frontier_and_climb} compare our method with the baselines under these bounds.

On AIME-2025, our orchestrator delegates 31.9\% of the problems and reaches 72.3\% accuracy, which gives the highest BOE of 1.077.
The clearest comparison is with DA-GRPO, which delegates at almost the same rate (30.6\%) and sends a similar share of hard problems to the expert.
Our method is 5.0 points more accurate, and it calls the expert less than half as often on easy problems.
Tool penalty, GAPG, and DynaCollab are more conservative.
They delegate only 9 to 18\% of the problems and keep most hard problems for the orchestrator, with hard tool rates of at most 0.346.
Tool penalty and DynaCollab still reach a high BOE, but their accuracy is 9 to 11 points lower than ours.
Outcome-only has the highest accuracy, 83.0\%, but it calls the expert on every problem.
\textbf{Our method thus gives the best balance between accuracy and expert usage}, and its expert calls follow problem difficulty most closely, with the highest expert-difficulty correlation of 0.758.

As \Cref{fig:frontier} shows, all trained methods on AIME-2025 lie above the Oracle bound.
This does not contradict the bound.
The bound is computed from the untrained orchestrator, and \textbf{RL training also makes the orchestrator stronger on its own}, so a trained orchestrator can go beyond what any routing of the untrained model achieves.
\Cref{section:results:self_improve} studies this effect in detail.
BOE therefore measures how far each method goes beyond the bound at its own delegation rate, and our method goes the furthest.

On GPQA, as \Cref{fig:frontier_gpqa} shows, we first observe the BOE score of all methods are generally lower than theirs on AIME25, because models' problem-selection ability and efficiency are not as good as on the previous benchmark. And they are slightly lower than the oracle.
However, our method still has the highest accuracy and the highest BOE.
It delegates 20.4\% of the problems, fewer than GAPG and DA-GRPO, yet it has an accuracy of 68.3\%, which is more accurate than both.
It also calls the expert on easy problems less often than all three prior delegation methods.
Tool penalty has a similar BOE, but it delegates only 12.2\% of the problems and is 3.8 points less accurate.
Our method again has the highest expert-difficulty correlation.

These results point to a common limitation of the baselines.
Existing methods treat an expert call as a cost.
A call can only lower the reward or leave it unchanged, and this holds even on hard problems where the expert is needed.
The baselines still learn to call the expert more on hard problems than on easy ones, as \Cref{tab:main_results} shows.
However, nothing in their rewards encourages a call on a hard problem, so the orchestrator remains cautious about the expert and its calls are less tied to problem difficulty.
In contrast, difficulty-aware reward shaping penalizes expert calls on easy problems and rewards them on hard ones.
This encourages the orchestrator to call the expert based on problem difficulty, which is directly reflected in its expert-difficulty correlation and achieve the highest on both benchmarks.

\begin{wrapfigure}{r}{0.3\textwidth}
  \vspace{-14pt}
  \centering
  \begin{subfigure}[t]{\linewidth}
    \centering
    \includegraphics[width=0.95\linewidth]{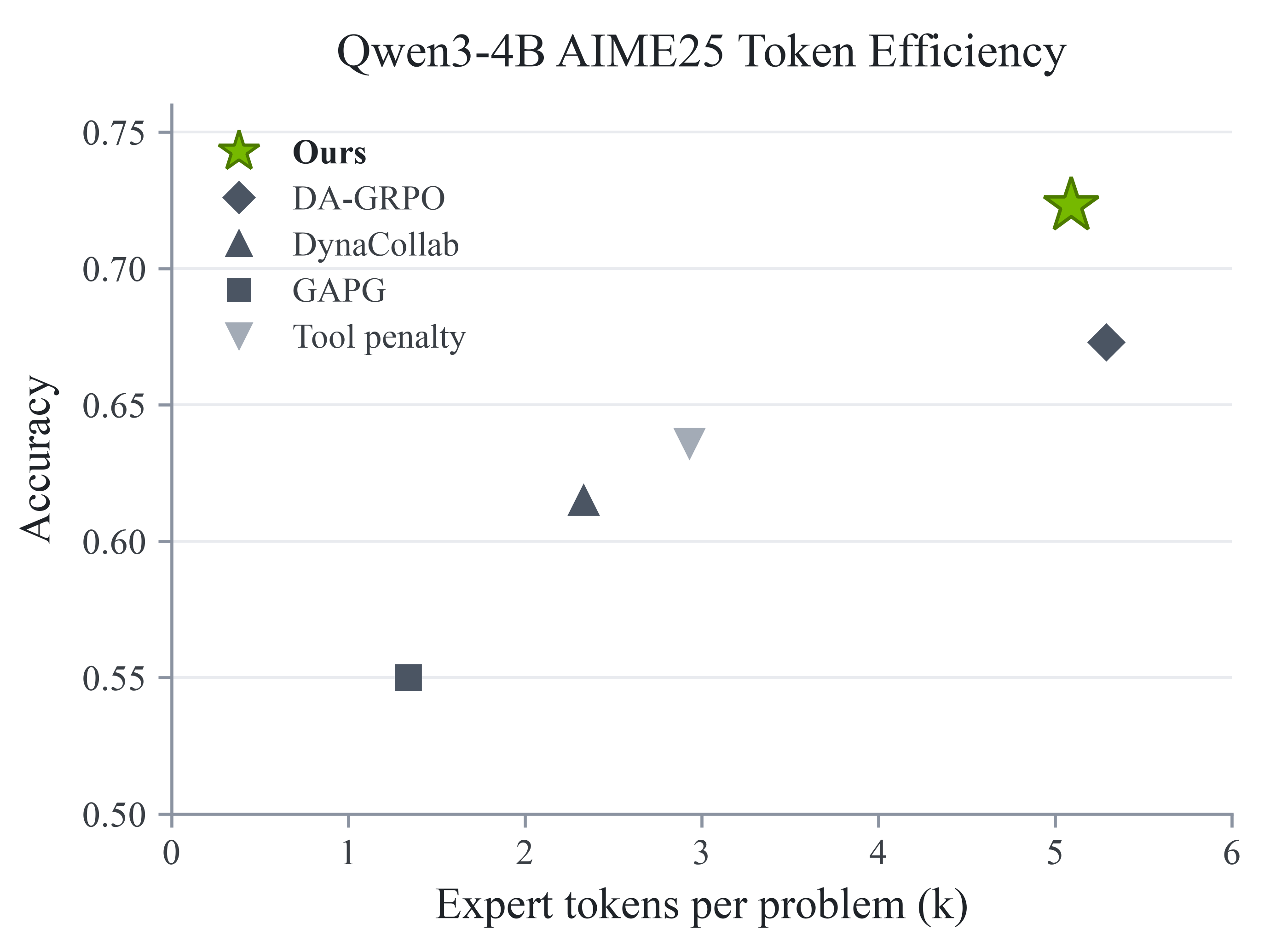}
    \vspace{-4pt}
    \caption{AIME-2025.}
    \label{fig:token-efficiency}
  \end{subfigure}
  \vspace{-2pt}
  \begin{subfigure}[t]{\linewidth}
    \centering
    \includegraphics[width=0.95\linewidth]{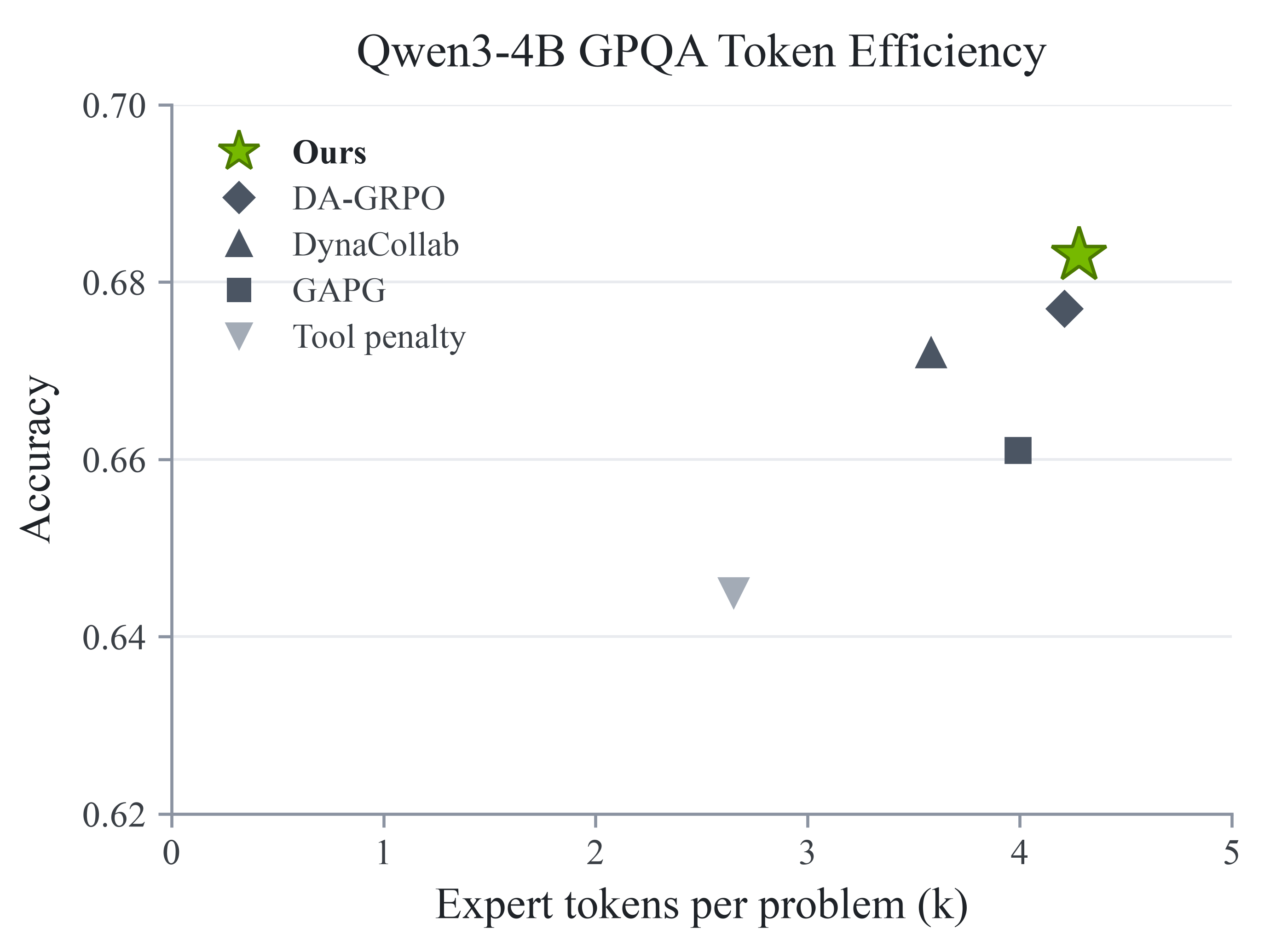}
    \vspace{-4pt}
    \caption{GPQA.}
    \label{fig:token-efficiency-gpqa}
  \end{subfigure}
  \vspace{-4pt}
  \caption{Accuracy versus average expert output tokens per problem.}
  \label{fig:token-efficiency-both}
  \vspace{-14pt}
\end{wrapfigure}

\paragraph{Token efficiency.}
Delegation rate counts how often the expert is called, but not how much each call costs.
We therefore also measure the cost of each method in expert tokens.
For every problem, we add up the output tokens of all expert calls, and we average this number over all problems, including those solved without the expert.
We do not count the tokens of the on-device orchestrator because it runs locally and its cost is small compared with calls to the cloud expert.
\Cref{fig:token-efficiency-both} plots accuracy against this cost for all methods.

On AIME-2025, our method uses slightly fewer expert tokens than DA-GRPO, yet it is 5.0 points more accurate.
GAPG, DynaCollab, and Tool penalty use fewer tokens, but they also lose much accuracy, since they leave most hard problems to the orchestrator.
For reference, the expert alone reaches 78.0\% with 12.3k tokens per problem, and our method keeps most of this accuracy with less than half of the expert tokens.
On GPQA, our method, DA-GRPO, and GAPG use a similar number of expert tokens, and our method is the most accurate among them.
On both benchmarks, our method is the most accurate among methods with a similar cost.
\textbf{The gain does not come from spending more expert tokens, but from spending them on the problems that need the expert.}
\Cref{app:token-efficiency} reports the detailed token usage of all methods.

\subsection{Training Dynamics}
\label{section:results:self_improve}
\label{section:results:when}

\begin{wrapfigure}{r}{0.4\textwidth}
  \vspace{-12pt}
  \centering
  \includegraphics[width=\linewidth]{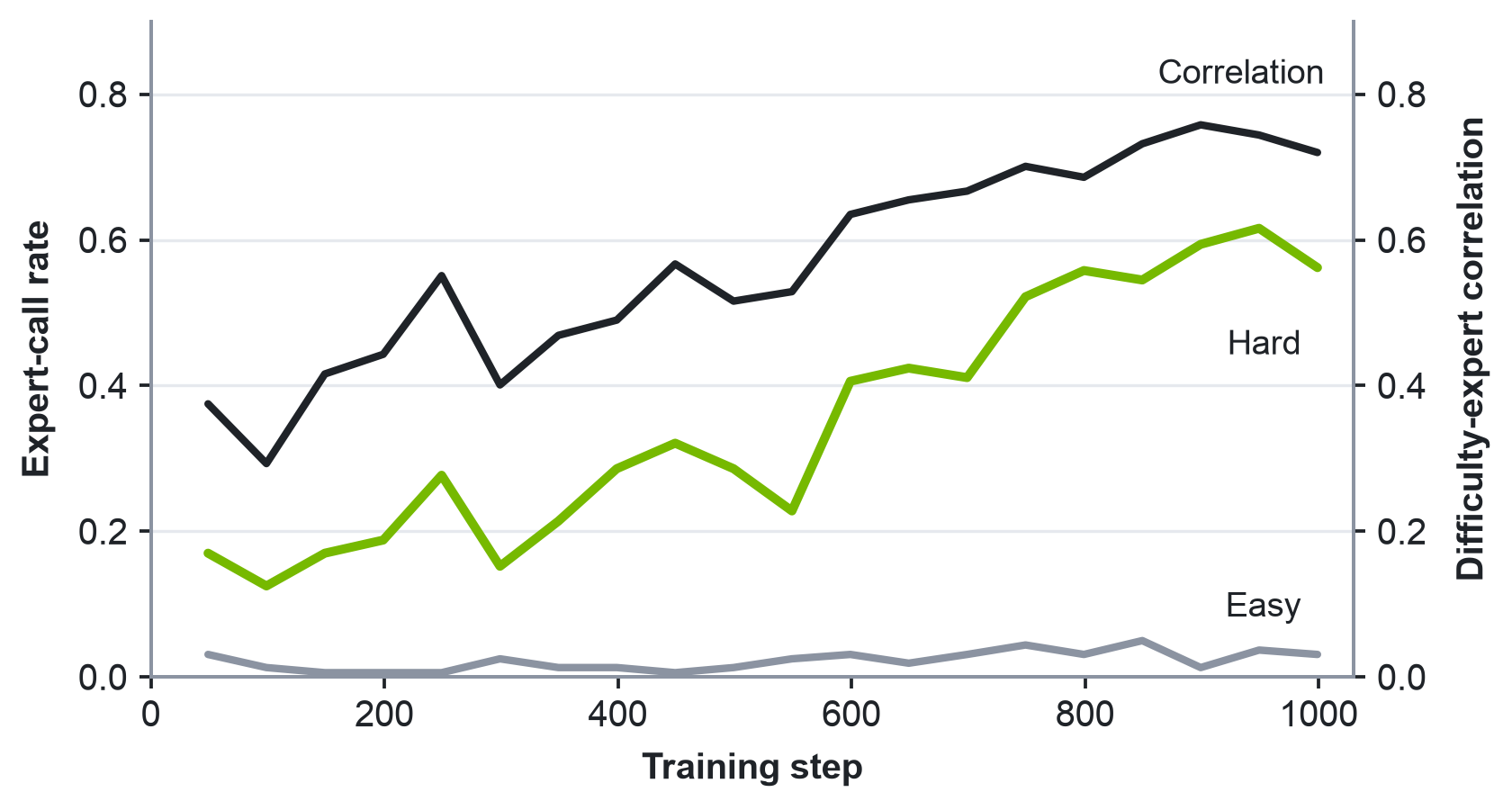}
  \caption{Expert-call rate on easy and hard problems of AIME-2025 and the expert-difficulty correlation during training, with $\toolPenalty = 0.25$ and $\toolBonus = 0.50$.}
  \label{fig:hard-recall}
  \vspace{-10pt}
\end{wrapfigure}
The results above show that our orchestrator delegates more selectively than the baselines.
We now look at how this behavior develops during training.
Training changes two things at once: when the orchestrator calls the expert, and how well it solves problems on its own.

\Cref{fig:hard-recall} tracks the expert-call rate on easy and hard problems of AIME-2025, together with the expert-difficulty correlation.
The expert-call rate on easy problems stays close to zero throughout training.
From the start, the orchestrator rarely calls the expert on problems it can already solve.
The expert-call rate on hard problems, in contrast, rises from about 0.2 to about 0.6.
This rise is slow in the first 550 steps and becomes faster after that.
Since the rate on easy problems barely changes, almost all new expert calls go to hard problems, and the expert-difficulty correlation rises from about 0.4 to above 0.7.
\textbf{The orchestrator therefore does not simply call the expert more often as training goes on, but learns to call it on hard problems.}
This matches the design of difficulty-aware reward shaping, which penalizes expert calls on easy problems and rewards them on hard ones.

\begin{wraptable}{r}{0.45\textwidth}
  \vspace{-15pt}
  \centering
  \small
  \caption{Accuracy (\%) of Qwen3-4B with the expert disabled, before and after training.}
  \label{tab:trained-vs-base}
  \begin{tabular}{lrrr}
    \toprule
    Benchmark & Base & Trained & Gain \\
    \midrule
    AIME-2025 & 49.0 & \textbf{52.9} & +3.9 \\
    GPQA & 61.6 & \textbf{62.2} & +0.6 \\
    \bottomrule
  \end{tabular}
  \vspace{-5pt}
\end{wraptable}
Better delegation is only part of the gain.
To check whether training also improves the orchestrator itself, we evaluate the base and trained 4B models with the prompt changed and the expert disabled on every problem.
As \Cref{tab:trained-vs-base} shows, training raises the accuracy from 49.0\% to 52.9\% on AIME-2025 and from 61.6\% to 62.2\% on GPQA.
Since neither model can call the expert here, these gains come from the orchestrator itself.
This explains why the trained orchestrators can exceed the Oracle bound on AIME-2025.
The bound is computed from the orchestrator before training and assumes that its own ability stays fixed.
During RL, however, GRPO rewards every correct rollout, whether or not it used the expert, so the same updates that teach the orchestrator when to delegate also make it a better problem solver.
Together, better delegation and a stronger orchestrator lift it above the bound.
On GPQA, the gain is small, which is consistent with the fact that no method reaches the Oracle bound on this out-of-domain benchmark.

\section{Analysis}
\subsection{Scaling the Cloud Expert}
\label{sec:discussion-expert-strength}



\begin{wrapfigure}{r}{0.45\textwidth}
  \vspace{-12pt}
  \centering
  \includegraphics[width=\linewidth]{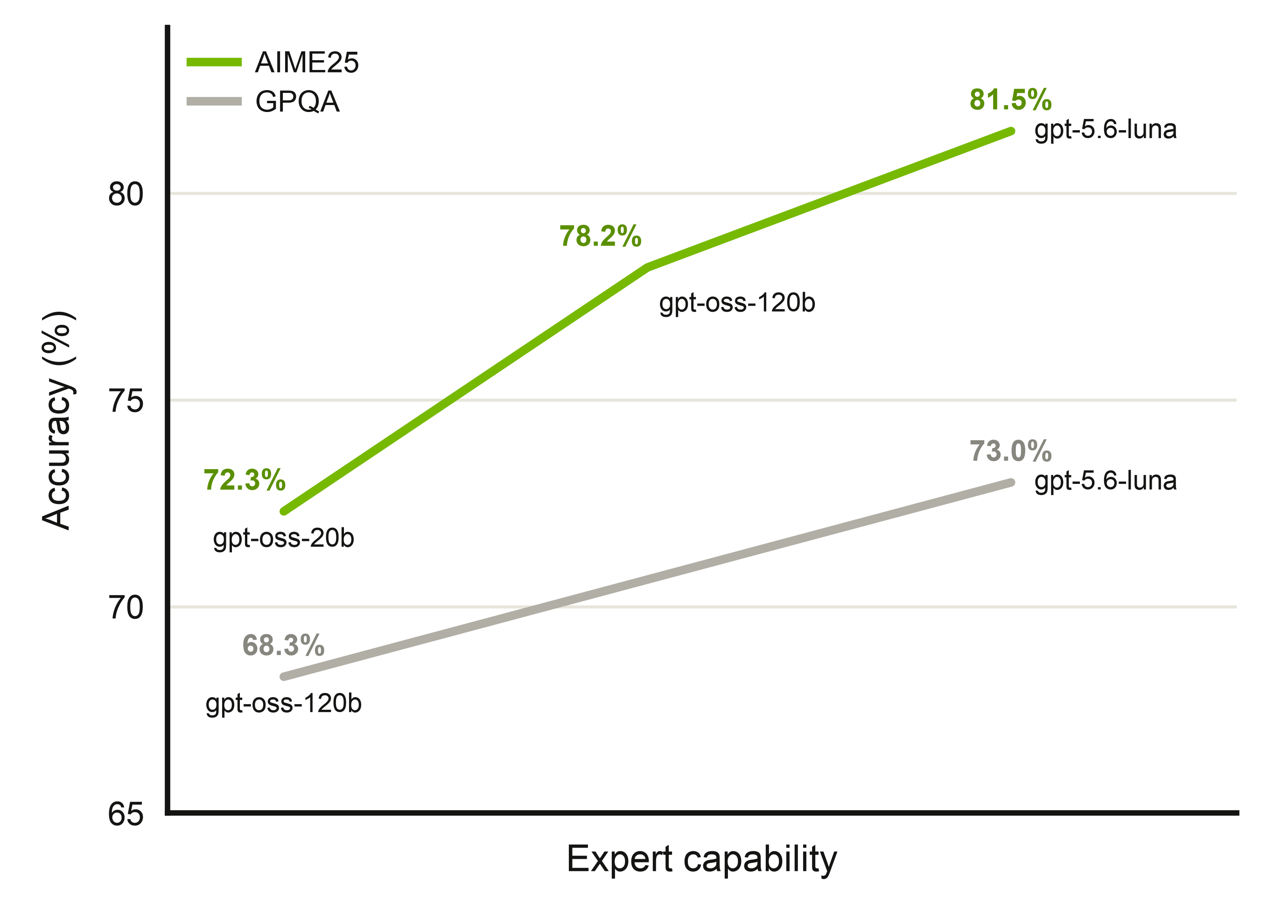}
  \caption{Accuracy of the trained 4B orchestrator with different cloud experts. The orchestrator is not retrained and delegates the same problems in every setting.}
  \label{fig:expert-scaling}
  \vspace{-10pt}
\end{wrapfigure}

A common way to improve an on-device system is to scale up the local model, but the local model is limited by the memory and compute of the device.
In our system, the cloud expert offers a second direction for scaling.
We therefore ask whether a stronger expert helps the same orchestrator without any retraining.
For each of the 4B model trained in our method in \Cref{section:results}, we keep all delegation decisions fixed and only replace the expert, and we report the average accuracy.

As \Cref{fig:expert-scaling} shows, accuracy rises steadily with the strength of the expert on both benchmarks.
On AIME-2025, replacing GPT-OSS-20B with GPT-OSS-120B raises accuracy from 72.3\% to 78.2\%, and GPT-5.6-Luna raises it further to 81.5\%.
On GPQA, replacing GPT-OSS-120B with GPT-5.6-Luna raises accuracy from 68.3\% to 73.0\%.
During training, the orchestrator only sees responses from GPT-OSS-20B, yet it also makes good use of responses from experts it has never seen.
This suggests that training teaches the orchestrator a general skill: it learns to read an expert's response and turn it into a correct final answer, rather than relying on the output of one specific expert.
The orchestrator can therefore benefit from better cloud models without any retraining.

\subsection{Other Reasoning Benchmarks}
\label{section:cross_dataset}

\begin{table*}[t]
\centering
\caption{Results on MATH-500 and AMC23, averaged over runs. \textbf{Bold} and \underline{underlined} denote the best and second-best results, excluding Outcome-only, which calls the expert on every problem.}
\label{tab:math_amc_results}
\resizebox{\columnwidth}{!}{%
\begin{tabular}{l cccc cccc}
\toprule
 & \multicolumn{4}{c}{\textbf{MATH-500}} & \multicolumn{4}{c}{\textbf{AMC23}} \\
\cmidrule(lr){2-5} \cmidrule(lr){6-9}
\textbf{Method} & Acc. (\%) & \makecell{Easy\\tool rate} & \makecell{Hard\\tool rate} & \makecell{Expert-difficulty\\correlation ($r$)}
 & Acc. (\%) & \makecell{Easy\\tool rate} & \makecell{Hard\\tool rate} & \makecell{Expert-difficulty\\correlation ($r$)} \\
\midrule
Outcome-only & 96.7 & 1.000 & 1.000 & -- & 98.7 & 1.000 & 1.000 & -- \\
Tool-penalty & 87.5 & 0.003 & 0.154 & \underline{0.438} & 95.6 & 0.007 & 0.344 & \underline{0.782} \\
\rowcolor{priorrow}
GAPG~\citep{fang2026bridgingondevicecloudllms} & 89.0 & 0.005 & 0.032 & 0.109 & 94.5 & 0.005 & 0.062 & 0.278 \\
\rowcolor{priorrow}
DynaCollab~\citep{zeng2026learningseekhelpdynamic} & 87.6 & 0.007 & 0.147 & 0.370 & 95.3 & 0.016 & 0.266 & 0.717 \\
\rowcolor{priorrow}
DA-GRPO~\citep{chen2026jointcontinuallearninglocal} & \underline{89.5} & 0.015 & 0.256 & 0.434 & \textbf{96.9} & 0.038 & 0.562 & 0.779 \\
\rowcolor{oursrow}
Ours & \textbf{90.7} & 0.005 & 0.212 & \textbf{0.455} & \underline{96.1} & 0.013 & 0.492 & \textbf{0.871} \\
\bottomrule
\end{tabular}
}
\end{table*}

A good orchestrator should call the expert only when a problem is hard for it.
AIME-2025 is hard for a 4B model, so a high delegation rate there is expected.
We now test the opposite case, where most problems are within the orchestrator's own ability.
We evaluate the same trained orchestrator on MATH-500 and AMC23 without any further training.
Both benchmarks are much easier than AIME-2025 for our orchestrator, and it is never told which benchmark a problem comes from.
Easy and hard problems are defined in the same way as in \Cref{section:setup}.
\Cref{tab:math_amc_results} reports the results, averaged over three runs for each method.

Our orchestrator performs well on both benchmarks, but accuracy is not the focus here.
The two benchmarks are both relatively easy, so all methods are close to saturation and their accuracies differ only slightly.
They also rarely call the expert on easy problems, with easy tool rates below 0.04.
The main difference lies in how they treat hard problems.
GAPG almost never calls the expert, with a hard tool rate of only 0.032 on MATH-500 and 0.062 on AMC23.
DynaCollab and Tool-penalty delegate more hard problems, but their expert calls still follow problem difficulty less closely than ours.
On the contrary, our orchestrator has the \textbf{highest expert-difficulty correlation} on both benchmarks, 0.455 on MATH-500 and 0.871 on AMC23.
This is the same pattern we observe on AIME-2025, even though the difficulty mix is very different.
During training, difficulty-aware reward shaping measures difficulty by each problem's no-expert solve rate, not by the dataset it comes from.
The orchestrator thus learns to judge difficulty from the problem itself, and this judgment transfers to new benchmarks.



\subsection{Personal-Assistant Tasks}
\label{sec:beyond-math}
\label{sec:claw-results}

\paragraph{Benchmark and setup.}


\begin{wraptable}{r}{0.55\textwidth}
  \vspace{-12pt}
  \centering
  \small
  \setlength{\tabcolsep}{3pt}
  \caption{Results on Claw-Eval with GPT-OSS-120B as the expert. \textbf{The base model scores 51.5\% and the expert alone scores 60.7\%.} Corr.\ is the expert-difficulty correlation. \textbf{Bold} and \underline{underlined} denote the best and second-best results, excluding Outcome-only.}
  \label{tab:claw_eval}
  \begin{tabular}{l cccccc}
    \toprule
    \multirow{2}{*}{\textbf{Method}} & \multirow{2}{*}{Score} & Tool & \multirow{2}{*}{BOE} & Easy & Hard & \multirow{2}{*}{Corr.} \\
     & & rate & & rate & rate & \\
    \midrule
    Outcome-only & 62.5 & 0.965 & 1.028 & 0.978 & 0.952 & $-$0.087 \\
    Tool-penalty & 55.1 & 0.063 & \underline{1.044} & 0.000 & 0.086 & 0.201 \\
    \rowcolor{priorrow}
    GAPG & 54.9 & 0.085 & 1.032 & 0.000 & 0.105 & 0.186 \\
    \rowcolor{priorrow}
    DynaCollab & \underline{55.4} & 0.090 & 1.040 & 0.022 & 0.120 & 0.170 \\
    \rowcolor{priorrow}
    DA-GRPO & 54.4 & 0.121 & 1.011 & 0.032 & 0.163 & \textbf{0.223} \\
    \rowcolor{oursrow}
    Ours & \textbf{57.0} & 0.107 & \textbf{1.065} & 0.022 & 0.144 & \underline{0.220} \\
    \bottomrule
  \end{tabular}
  \vspace{-8pt}
\end{wraptable}


We next test whether the delegation behavior learned on single-turn reasoning transfers to multi-turn agentic tasks.
We use Claw-Eval~\citep{ye2026clawevaltrustworthyevaluationautonomous}, a benchmark of human-verified personal-assistant tasks.
In each task, the agent works in a sandbox with simulated services such as email, calendars, and files, and it must complete a workflow over many turns of tool calls.
Each run is graded from execution traces, service logs, and the final environment state, and receives a score between 0 and 1 that combines task completion, safety, and robustness.
We report the average score over all tasks.
These tasks differ from our training problems in several ways.
They have no single final answer, each action changes the environment, and the orchestrator never saw such tasks during training.
Claw-Eval has three task groups.
We use the general workflow tasks (161 tasks) and the multi-turn dialogue tasks (38 tasks), which are labeled \texttt{T} and \texttt{C} in the release.
We skip the multimodal group because Qwen3-4B-Instruct accepts only text.
We evaluate all trained models without any further training and use GPT-OSS-120B as the expert.
Because the tasks are multi-turn, we use a different escalation plan.
Once the orchestrator asks for help at any turn, we hand the whole task to the expert, which completes all remaining turns instead of answering a single request and returning control, so $\toolRate$ is the fraction of tasks that the orchestrator escalates.
To label the difficulty, we run the base model three times on each task.
A task is easy if all three runs receive scores at least 75\% and hard if none of them does.

\begin{wrapfigure}{r}{0.4\textwidth}
  \vspace{-12pt}
  \centering
  \includegraphics[width=\linewidth]{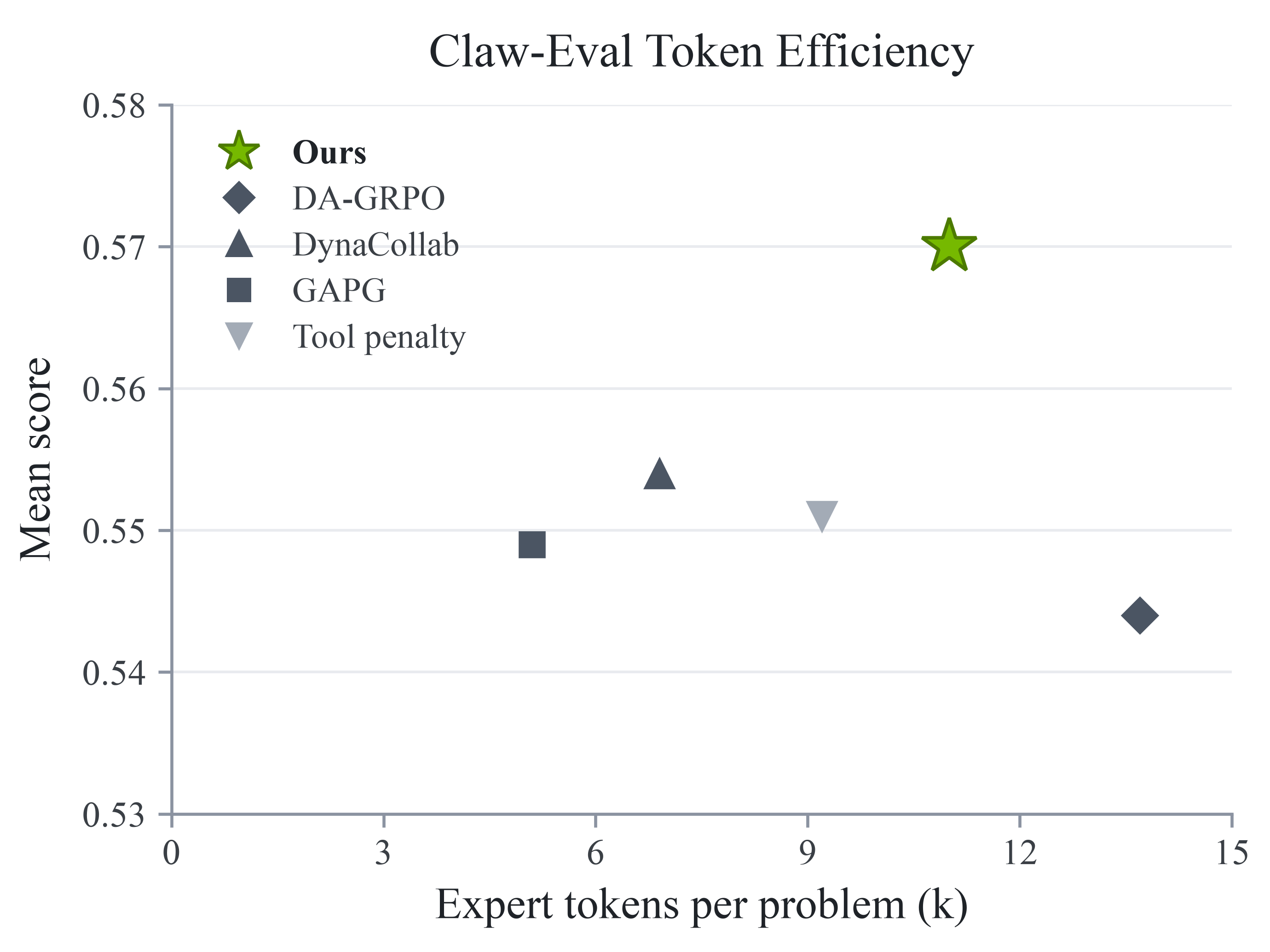}
  \caption{Claw-Eval score versus expert tokens per task, counting both input and output tokens.}
  \label{fig:claw_eval_efficiency}
  \vspace{-10pt}
\end{wrapfigure}

\paragraph{Results.}
\Cref{tab:claw_eval} compares our method with the baselines.
Our method reaches the highest score of 57.0\% while escalating only 10.7\% of the tasks, and it has the highest BOE of 1.065.
Tool-penalty, GAPG, and DynaCollab escalate fewer tasks and stay close to the Oracle bound, but their scores are lower than ours.
DA-GRPO escalates the most tasks among the selective methods, but it has the lowest BOE score.
Its expert-difficulty correlation is similar to ours, but its extra escalations do not turn into a higher score.
The comparison suggests that higher Correlation does not necessarily implies higher BOE score because expert could still make mistake which results in no score gain.
Outcome-only matches the expert alone, but only because it escalates almost every task.
As on AIME-2025, our method goes beyond the Oracle bound, so training has improved the orchestrator itself as well as its escalation decisions, even on tasks it never saw during training.
More detailed evaluation results are in \Cref{app:claw-eval}.

\paragraph{Token efficiency.}
On AIME-2025 and GPQA, we measure the expert's cost by its output tokens.
On Claw-Eval, this would underestimate the cost.
After a handoff, the expert must read the full task history at every turn, including earlier messages and tool outputs, so most of its tokens are input tokens.
We therefore count both the input and output tokens of the expert, averaged over all tasks.
\Cref{fig:claw_eval_efficiency} plots the score of each method against this cost.
Our method reaches the highest score while using fewer expert tokens than DA-GRPO, which spends the most tokens but has the lowest score among the selective methods.
GAPG, DynaCollab, and Tool-penalty use fewer tokens, but their scores are clearly lower than ours.
The pattern matches what we observe on AIME-2025: at a similar cost, our method gains the most from the expert, because it spends the expert's tokens on the tasks that need it.


\section{Conclusion}
\label{section:conclusion}


In this paper, we studied efficient hybrid intelligence, where a small local model solves most problems itself and calls a stronger cloud expert only when needed.
Unlike prior methods that treat expert call as a cost, we proposed difficulty-aware reward shaping, which penalizes expert calls on easy problems and rewards them on hard ones.
After RL training, the local model achieved the best balance between accuracy and expert usage among heuristic rewards and prior delegation methods, and the training improves both its own ability and its selection of problems to delegate.
As a result, it achieved the highest Budget-Oracle Efficiency among all methods on AIME-2025 and GPQA, and it also exceeded the Oracle bound on the multi-turn personal-assistant tasks of Claw-Eval.
These results suggest that a small local model can be the main reasoner in an efficient hybrid system, as long as it learns to ask for help on the right problems.


\bibliographystyle{unsrtnat}
\bibliography{bibliography}

\appendix

\section{Background: Group Relative Policy Optimization}
\label{app:grpo}

We train the orchestrator with Group Relative Policy Optimization (GRPO)~\citep{shao2024deepseekmath}, a variant of PPO~\citep{schulman2017proximalpolicyoptimizationalgorithms} for training language models with outcome rewards.
PPO needs a learned value model to estimate the baseline of each token.
GRPO removes the value model and instead estimates the advantage from a group of responses to the same prompt.

For each problem $q$, the old policy $\pi_{\theta_{\text{old}}}$ samples a group of $G$ rollouts $\{o_1, \dots, o_G\}$, and each rollout receives a scalar reward $r_i$ as defined in \Cref{eq:reward}.
The advantage of rollout $i$ is its reward normalized within the group:
\begin{equation}
  \hat{A}_i = \frac{r_i - \operatorname{mean}(\{r_j\}_{j=1}^{G})}{\operatorname{std}(\{r_j\}_{j=1}^{G})}.
  \label{eq:grpo-adv}
\end{equation}
All tokens of rollout $i$ share the same advantage.
A rollout that scores above the group mean is reinforced, and one that scores below it is discouraged.
The policy is then updated with a clipped objective:
\begin{equation}
  \mathcal{J}(\theta) = \mathbb{E}_{q,\{o_i\}}
  \left[ \frac{1}{G} \sum_{i=1}^{G} \frac{1}{|o_i|} \sum_{t=1}^{|o_i|}
  \Big( \min\big( \rho_{i,t} \hat{A}_i,\;
  \operatorname{clip}(\rho_{i,t}, 1-\epsilon, 1+\epsilon)\, \hat{A}_i \big)
  - \lambda_{\text{KL}}\, D_{\text{KL}}\big(\pi_\theta \,\|\, \pi_{\text{ref}}\big) \Big) \right],
  \label{eq:grpo}
\end{equation}
where
\begin{equation}
  \rho_{i,t} = \frac{\pi_\theta(o_{i,t} \mid q, o_{i,<t})}{\pi_{\theta_{\text{old}}}(o_{i,t} \mid q, o_{i,<t})}
\end{equation}
is the probability ratio between the current and old policies.
Clipping keeps each update close to the old policy, and the KL term keeps the policy close to a reference model $\pi_{\text{ref}}$.

\section{Detailed Token Efficiency Results}
\label{app:token-efficiency}

\begin{wraptable}{r}{0.55\textwidth}
  \vspace{-12pt}
  \centering
  \small
  \setlength{\tabcolsep}{2.5pt}
  \caption{Expert token usage on AIME-2025 and GPQA. $T$ is the expected number of expert completion tokens per attempt in thousands, and $\Delta$Acc / 1k is the accuracy gain over the base model, in percentage points per 1k expert tokens.}
  \label{tab:token_efficiency}
  \begin{tabular}{l ccc ccc}
    \toprule
     & \multicolumn{3}{c}{\textbf{\textit{AIME25}}} & \multicolumn{3}{c}{\textbf{\textit{GPQA}}} \\
    \cmidrule(lr){2-4} \cmidrule(lr){5-7}
    \textbf{Method} & Acc. & $T$ & $\Delta$Acc/1k & Acc. & $T$ & $\Delta$Acc/1k \\
    \midrule
    Outcome-only & 83.0 & 29.99 & 1.13 & 79.8 & 38.03 & 0.48 \\
    Tool penalty & 63.6 & 2.93 & 4.98 & 64.5 & 2.65 & 1.10 \\
    GAPG & 55.0 & 1.34 & 4.49 & 66.1 & 3.99 & 1.14 \\
    DynaCollab & 61.5 & 2.33 & 5.36 & 67.2 & 3.58 & 1.56 \\
    DA-GRPO & 67.3 & 5.29 & 3.46 & 67.7 & 4.21 & 1.45 \\
    Ours & 72.3 & 5.09 & 4.57 & 68.3 & 4.28 & 1.57 \\
    \bottomrule
  \end{tabular}
  \vspace{-8pt}
\end{wraptable}

\Cref{tab:token_efficiency} gives the detailed results behind \Cref{fig:token-efficiency-both}.
For each method, we report the expected number of expert completion tokens per attempt, $T$, and the accuracy gain over the base model per 1k expert tokens, $\Delta$Acc / 1k.

Our method does not always have the highest $\Delta$Acc / 1k.
On AIME-2025, DynaCollab~\citep{zeng2026learningseekhelpdynamic}, Tool penalty, and GAPG~\citep{fang2026bridgingondevicecloudllms} reach a similar or higher ratio, and on GPQA, DynaCollab is also similar to ours.
This is because $\Delta$Acc / 1k is an average ratio, and it favors methods that spend few expert tokens.
These methods call the expert on only a small number of problems, so they spend little and also gain little accuracy.
Our method instead sends more hard problems to the expert.
Hard problems usually need longer responses from the expert, and the expert is also less likely to solve them.
Each additional point of accuracy on these problems therefore costs more expert tokens.
The table shows this trend clearly.
As $T$ grows, $\Delta$Acc / 1k tends to drop, and Outcome-only, which calls the expert on every problem, has by far the lowest ratio on both benchmarks.

For this reason, we compare methods by their accuracy at a similar cost rather than by $\Delta$Acc / 1k alone.
DA-GRPO~\citep{chen2026jointcontinuallearninglocal} uses a similar number of expert tokens as our method on both benchmarks.
On AIME-2025, our method uses slightly fewer tokens and is 5.0 points more accurate, which gives a much higher $\Delta$Acc / 1k.
On GPQA, our method is also more accurate than DA-GRPO and GAPG at a similar cost.
The methods with a higher ratio stop at a much lower accuracy, while our method continues to gain accuracy from the extra expert tokens it spends on hard problems.

\section{Additional Claw-Eval Results}
\label{app:claw-eval}

\begin{table*}[t]
\centering
\caption{Full results on Claw-Eval with GPT-OSS-120B as the expert. \textbf{Bold} and \underline{underlined} denote the best and second-best results, excluding Outcome-only, which calls the expert on almost every task.}
\label{tab:claw_eval_full}
\resizebox{\textwidth}{!}{%
\begin{tabular}{l c ccc ccc ccc}
\toprule
\multirow{2}{*}{\textbf{Method}} & \multirow{2}{*}{Tool rate} & \multicolumn{3}{c}{Score (\%)} & \multicolumn{3}{c}{BOE} & Easy & Hard & Expert-difficulty \\
\cmidrule(lr){3-5} \cmidrule(lr){6-8}
 & & Pass & Acc & Mean & Pass & Acc & Mean & tool rate & tool rate & correlation ($r$) \\
\midrule
Outcome-only & 0.965 & 41.5 & 68.0 & 62.5 & 1.046 & 1.038 & 1.028 & 0.978 & 0.952 & $-$0.087 \\
Tool-penalty & 0.063 & 25.9 & 56.4 & 55.1 & 1.058 & 1.125 & \underline{1.044} & 0.000 & 0.086 & 0.201 \\
\rowcolor{priorrow}
GAPG~\citep{fang2026bridgingondevicecloudllms} & 0.085 & \underline{27.6} & 56.1 & 54.9 & \underline{1.107} & 1.102 & 1.032 & 0.000 & 0.105 & 0.186 \\
\rowcolor{priorrow}
DynaCollab~\citep{zeng2026learningseekhelpdynamic} & 0.090 & 24.8 & \underline{58.8} & \underline{55.4} & 0.989 & \underline{1.150} & 1.040 & 0.022 & 0.120 & 0.170 \\
\rowcolor{priorrow}
DA-GRPO~\citep{chen2026jointcontinuallearninglocal} & 0.121 & 26.0 & 56.1 & 54.4 & 1.010 & 1.077 & 1.011 & 0.032 & 0.163 & \textbf{0.223} \\
\rowcolor{oursrow}
Ours & 0.107 & \textbf{28.7} & \textbf{61.1} & \textbf{57.0} & \textbf{1.130} & \textbf{1.184} & \textbf{1.065} & 0.022 & 0.144 & \underline{0.220} \\
\bottomrule
\end{tabular}%
}
\end{table*}

This appendix reports the full Claw-Eval results summarized in \Cref{sec:claw-results}.
All runs use the 199 text-only tasks, with 161 general workflow tasks and 38 multi-turn dialogue tasks.

\paragraph{Metrics.}
Each task receives a score between 0 and 1.
The main text uses the mean score over all tasks.
Here we also report two threshold metrics.
The pass rate is the fraction of tasks with a score of at least 0.75, the official threshold, and accuracy is the fraction of tasks with a score of at least 0.5.
For each metric, we compute the Random and Oracle bounds and BOE in the same way as in \Cref{section:bounds}.

\paragraph{Results.}
\Cref{tab:claw_eval_full} shows that our method is the best among the selective methods under all three metrics.
It has the highest pass rate, accuracy, and mean score, and also the highest BOE under each metric.
The baselines are less consistent.
GAPG is second in pass rate, while DynaCollab is second in accuracy and mean score, and DynaCollab even falls below the Oracle bound in pass rate.
Outcome-only reaches the highest scores, but it escalates almost every task.
Tool penalty and GAPG never escalate easy tasks, but they also escalate few hard tasks, which limits their gains.
DA-GRPO escalates the most hard tasks, and its expert-difficulty correlation is similar to ours, but its scores and BOE are lower under all three metrics.

\section{Difficulty of the Training Data}
\label{app:data-difficulty}

\begin{wraptable}{r}{0.55\textwidth}
  \vspace{-12pt}
  \centering
  \small
  \setlength{\tabcolsep}{1pt}
  \caption{Training sets for the data-difficulty ablation. Uns.\ denotes Unsolvable problems.}
  \label{tab:data-mixtures}
  \begin{tabular}{lcc}
    \toprule
    Training set & Size & Hard/Medium/Easy/Unsolvable/Non-Math \\
    \midrule
    Full & 179,698 & 11K/14K/72K/20K/62K \\
    Full-18K & 18,000 & 1,102/1,421/7,275/1,986/6,216 \\
    Hard-0\% & 18,000 & 0/9,900/8,100/0/0 \\
    Hard-15\% & 18,000 & 2,700/9,000/6,300/0/0 \\
    Hard-30\% & 18,000 & 5,400/8,100/4,500/0/0 \\
    \bottomrule
  \end{tabular}
  \vspace{-8pt}
\end{wraptable}

Difficulty-aware reward shaping relies on the no-expert solve rate $\psolve$, so its learning signal depends on which problems appear in training.
We therefore study how the difficulty of the training data affects the learned delegation.
\textbf{We focus on math problems in this study.}
We label each math problem by the no-expert solve rate of the base model, computed from 16 samples, and use the same thresholds as in our evaluation.
A problem is Easy if this solve rate is at least 0.7, Hard if it is below 0.3, and Medium otherwise.
For a Hard problem, if the \textbf{expert solve rate} is lower than 0.5, we further identify it as Unsolvable.
We compare five training sets, summarized in \Cref{tab:data-mixtures}.
\textbf{Full} is the full training data of our main experiments, with its natural share of each difficulty level.
\textbf{Full-18K} is a random subset of 18,000 problems from the Full that keeps the same proportion.
For other variants, we first filter out the unsolvable problems because they usually provide little learning signal.
We also filter out all non-math problems, such as problems from Reasoning Gym and SCP-116K.
\textbf{Hard-0\%}, \textbf{Hard-15\%}, and \textbf{Hard-30\%} are built from the filtered data, and they have the same size as Full-18K and differ only in the difficulty of the problems.
All runs use the same reward and settings as our main experiments, and only the training data changes.

\begin{table}[t]
\centering
\caption{Results on AIME-2025 with different training sets. Full is the training set of our main experiments. \textbf{Bold} and \underline{underlined} denote the best and second-best results.}
\label{tab:data_ablation}
\resizebox{\columnwidth}{!}{%
\begin{tabular}{l cccccc}
\toprule
\multirow{2}{*}{\textbf{Training set}} & \multirow{2}{*}{Accuracy (\%)} & \multirow{2}{*}{Tool rate} & \multirow{2}{*}{BOE} & Easy & Hard & Expert-difficulty \\
 & & & & tool rate & tool rate & correlation ($r$) \\
\midrule
Full & \textbf{72.3} & 0.319 & \underline{1.077} & 0.013 & 0.594 & 0.758 \\
Full-18K & 65.2 & 0.259 & 1.023 & 0.023 & 0.495 & 0.712 \\
Hard-0\% & 66.5 & 0.206 & \textbf{1.096} & 0.019 & 0.395 & 0.676 \\
Hard-15\% & 70.7 & 0.320 & 1.052 & 0.032 & 0.630 & \underline{0.790} \\
Hard-30\% & \textbf{72.3} & 0.381 & 1.031 & 0.039 & 0.701 & \textbf{0.798} \\
\bottomrule
\end{tabular}%
}
\end{table}

\Cref{tab:data_ablation} shows the results on AIME-2025.
Adding Hard problems makes the local model call the expert more often, mostly on hard problems.
Firstly, since Full-18K has the same composition as Full but is much smaller, the BOE and the Expert-difficuly correlation are worse than Full, suggesting that better accuracy-efficiency balance usually requires larger training dataset.
Hard-0\% has the highest BOE but a low accuracy,
because most of its problems are Medium, which mainly help the local model improve on its own rather than learn when to call the expert. And the improvement from the local model will also increase the BOE.
From Hard-0\% to Hard-30\%, the hard tool rate rises from 0.395 to 0.701, accuracy rises from 66.5\% to 72.3\%, and the expert-difficulty correlation rises from 0.676 to 0.798.
However, BOE drops from 1.096 to 1.031, because calling the expert more often does not always pay off. Because many of the extra calls go to the hard problems, where the expert itself is not always correct. On these problems, the local model spends many expert tokens but gains little accuracy. Therefore, its accuracy grows more slowly than the Oracle bound and BOE goes down.
The results also show that higher expert-difficulty correlation does not automatically imply higher BOE.
\textbf{Hard-0\%}, \textbf{Hard-15\%}, and \textbf{Hard-30\%} generally have a higher BOE and correlation compared to Full-18K, suggesting that removing the most difficult problems is helpful during training.
Hard-30\% has the same highest accuracy as Full but with a lower BOE.
Therefore, our original training recipe still gives a good balance between accuracy and expert usage without any filtering of the training data.

\section{Extended Related Work}
\label{app:related}

This section gives more details of the related work in \Cref{section:related_work}.

\paragraph{Routing and cascading.}
Many works try to reduce cost by choosing which model should answer each query.
Routers choose the model before generation.
They use the prompt to predict whether a small model is good enough, based on preference data, predicted difficulty, or learned query embeddings~\citep{ong2024routellm,ding2024hybridllmcostefficientqualityaware,chen2024routerdcquerybasedrouterdual,feng2025graphroutergraphbasedrouterllm}.
Cascades choose the model after generation.
A cheap model answers first, and the query is sent to a stronger model if a checker shows that the answer may be wrong~\citep{chen2023frugalgpt,aggarwal2025automixautomaticallymixinglanguage,gupta2024languagemodelcascadestokenlevel}.
\citet{dekoninck2025cascade} put routing and cascading into one framework, and RouterBench~\citep{hu2024routerbenchbenchmarkmultillmrouting} is a benchmark to compare different routers.
In these methods, the decision is made by a separate module, and the models themselves are not trained.

\paragraph{Collaboration between small and large models.}
Some works let a small model and a large model generate one response together.
At the token level, speculative decoding uses the large model to verify the tokens drafted by the small model~\citep{leviathan2023speculative}, and Co-LLM and CITER learn which model should generate each token~\citep{shen2024learningdecodecollaborativelymultiple,zheng2025citercollaborativeinferenceefficient}.
At the step level, SplitReason trains a small model to give its hardest reasoning segments to a large model~\citep{akhauri2025splitreasonlearningoffloadreasoning}.
Speculative Thinking lets the large model take over at reflection points~\citep{yang2026speculativethinkingenhancingsmallmodel}, and LLM Shepherding asks the large model for short hints instead of full answers~\citep{dong2026payhintsanswersllm}.
Minions uses the opposite roles: the cloud model splits a long-context task, and the local model solves each part~\citep{narayan2025minions}.
For a broader view of edge--cloud collaboration, we refer to the surveys by \citet{li2025collaborativeinferencelearningedge} and \citet{liu2026largesmallmodelcollaborationenhancing}.
Most of these methods need labels of which parts are hard, or they do not train the small model.
In our work, the local model calls the expert inside its own reasoning, learns when to call only from the task reward, and still writes the final answer by itself.

\paragraph{Learning when to call tools.}
Toolformer and ReAct show that language models can call tools during reasoning~\citep{schick2023toolformer,yao2023react}.
Recent works use RL to teach models when to call code interpreters, search engines, or retrievers, with only the final answer as reward~\citep{feng2025retool,jin2025searchr1trainingllmsreason,song2025r1searcherincentivizingsearchcapability,asai2023selfraglearningretrievegenerate}.
This kind of training often makes the model call tools too much.
OTC adds a penalty on the number of tool calls~\citep{wang2025actingreasoningmoreteaching}, and SMART trains the model to use tools only for what it does not know~\citep{qian2025smartselfawareagenttool}.
When the tool is another model, ToolOrchestra trains an orchestrator to use many tools and models with rewards on outcome, efficiency, and user preference~\citep{su2025toolorchestra}, and Router-R1 adds a cost reward to multi-round routing~\citep{zhang2025routerr1teachingllmsmultiround}.
In these methods, each call has the same cost on every problem.
Our reward is different, because it depends on how hard the problem is for the current model.

\paragraph{Learning when to ask for help.}
The works most related to ours train a small model to decide when to ask a larger model for help.
GAPG~\citep{fang2026bridgingondevicecloudllms} gives a fixed reward to each outcome, and a correct answer with help always receives less reward than one without help.
DynaCollab~\citep{zeng2026learningseekhelpdynamic} penalizes requests using easy and hard labels assigned before training.
DA-GRPO~\citep{chen2026jointcontinuallearninglocal} subtracts a call cost whose weight grows when the request rate exceeds a preset budget.
SWE-Protégé~\citep{kon2026sweprotegelearningselectivelycollaborate} relies on supervised warm-up and a judge of whether each request is needed.
In all of these methods, asking for help can only lower the reward, even on problems the small model cannot solve.
Our reward instead also rewards expert calls on hard problems, and it measures difficulty by the current policy's own no-expert solve rate, so it needs no labels, budgets, or judges.
Selective prediction and learning to defer also decide when to hand an input to an expert~\citep{geifman2017selective,cortes2016rejection,mozannar2020defer,fanconi2025cascadedlanguagemodelscosteffective}, but they keep the predictor fixed, while we train the predictor together with its deferral rule.

\section{Future Directions}
\label{section:discussion}

Our orchestrator is trained only on single-turn reasoning problems, yet it already transfers to the multi-turn personal-assistant tasks of Claw-Eval.
A natural next step is to train it directly on harder, long-horizon agentic tasks, where a single task may involve many tool calls and the orchestrator must decide at each step whether to continue on its own or ask the expert.
Such an orchestrator could then be evaluated on software-engineering and command-line benchmarks such as SWE-bench~\citep{jimenez2024swebench} and Terminal-Bench~\citep{merrill2026terminalbenchbenchmarkingagentshard}.
These settings would test whether difficulty-aware reward shaping still makes delegation selective when tasks are long and rewards are sparse.

\end{document}